\documentclass{article}
\usepackage{microtype}      
\usepackage{amsmath,amssymb}
\usepackage{graphicx}
\usepackage{xcolor}
\usepackage{booktabs,array,colortbl}
\usepackage{pifont}
\usepackage[most]{tcolorbox}
\usepackage{url}
\usepackage{hyperref}

\usepackage[preprint]{icml2027}

\graphicspath{{figures/}}

\definecolor{armred}{HTML}{C00000}   
\definecolor{armblue}{HTML}{2F5597}  
\definecolor{armfill}{HTML}{EDEDED}  
\definecolor{armband}{HTML}{D9D9D9}  
\hypersetup{colorlinks=true, linkcolor=armblue, citecolor=armblue, urlcolor=armblue}

\newcommand{\pold}{\pi_{\theta_{\mathrm{old}}}}          
\newcommand{\pref}{\pi_{\mathrm{ref}}}                   
\newcommand{\svec}{\mathbf{s}}                           
\newcommand{\yvec}{\mathbf{y}}                           
\newcommand{\scf}{\mathbf{s}_{\mathrm{cf}}^{(i,g)}}      
\newcommand{\plcc}{\rho_{\mathrm{P}}}
\newcommand{\srcc}{\rho_{\mathrm{S}}}
\newcommand{\rcorr}{r^{\mathrm{corr}}_{i,g}}
\newcommand{\rabs}{r^{\mathrm{abs}}_{i,g}}
\newcommand{\rfmt}{r^{\mathrm{fmt}}_{i,g}}
\newcommand{\lcorr}{\lambda_{\mathrm{corr}}}
\newcommand{\labs}{\lambda_{\mathrm{abs}}}
\newcommand{\lfmt}{\lambda_{\mathrm{fmt}}}
\newcommand{\eadv}{\varepsilon_{\mathrm{adv}}}
\newcommand{\elow}{\varepsilon_{\mathrm{low}}}
\newcommand{\ehigh}{\varepsilon_{\mathrm{high}}}
\newcommand{\Jarm}{J_{\mathrm{ARM}}}
\newcommand{\KL}{D_{\mathrm{KL}}}
\DeclareMathOperator{\clip}{clip}
\DeclareMathOperator{\rank}{rank}

\newcommand{\best}[1]{\textcolor{armred}{\textbf{#1}}}
\newcommand{\second}[1]{\textcolor{armblue}{\underline{#1}}}
\newcommand{\ours}{\rowcolor{armfill}}
\newcommand{\sel}{\cellcolor{armfill}}
\newcommand{\mns}{\llap{\textminus}}
\newcommand{\grouplabel}[1]{\textit{#1}}
\newlength{\armgap}
\newcolumntype{G}{>{\hspace{\armgap}}c}

\newcommand{\armtable}[4]{\fontsize{#1}{#2}\selectfont\setlength{\tabcolsep}{#3}\setlength{\armgap}{#4}%
  \setlength{\aboverulesep}{0pt}\setlength{\belowrulesep}{0pt}\renewcommand{\arraystretch}{1.15}}
\newcommand{\marklegend}{Best in \best{red}, second-best in \second{blue}}

\DeclareMathSizes{6.6}{6.6}{5}{5}
\DeclareMathSizes{7}{7}{5}{5}

\newcommand{\step}[1]{\ding{\numexpr181+#1\relax}}

\icmltitlerunning{ARM for Image Aesthetic Assessment}

\makeatletter

\renewcommand{\footnoterule}{%
  \kern -3pt
  \hrule width \columnwidth height 0.4pt
  \kern 2.6pt
}

\newcommand{\customAuthorNotice}{%
  \begingroup
    \renewcommand{\thefootnote}{}%
    \renewcommand{\@makefnmark}{}%
    \renewcommand{\@makefntext}[1]{%
      \noindent ##1%
    }%
    \footnotetext{%
      \raggedright
      \normalfont
      \setlength{\parindent}{0pt}%
      \setlength{\parskip}{0pt}%
      \textsuperscript{\ensuremath{\dagger}} Project Leader.
      \quad
      \textsuperscript{\ensuremath{\ddagger}} Corresponding Author.
      \par
      \textit{Zhaowang Wu, Boyong Du, Weiwei Duan, and Yuxiang Nong completed this work during an internship at OPPO.}
      \par\vspace{3pt}
      \textit{Preprint. \today.}%
    }%
  \endgroup
}

\makeatother

\begin{document}

\twocolumn[

  \icmltitle{ARM: Aligning Rewards with Metrics for Image Aesthetic Assessment}

  \ificmlshowauthors

    \vspace{-6pt}

    {
      \centering
      \setlength{\parskip}{0pt}


      {\fontsize{11}{15}\selectfont
        \textbf{Zhaowang Wu}\textsuperscript{1,5}\quad
        \textbf{Lin Liao}\textsuperscript{1}\quad
        \textbf{Boyong Du}\textsuperscript{2,5}\quad
        \textbf{Weiwei Duan}\textsuperscript{3,5}\quad
        \textbf{Yuxiang Nong}\textsuperscript{1,5}\quad
        \textbf{Kaixin Deng}\textsuperscript{4}\\
        \textbf{Kang Yin}\textsuperscript{5}\quad
        \textbf{Yi Zhang}\textsuperscript{5}\quad
        \textbf{Xiaotong Wu}\textsuperscript{5}\quad
        \textbf{Lunxi Yuan}\textsuperscript{5,\ensuremath{\dagger}}\quad
        \textbf{Hua Yan}\textsuperscript{1,\ensuremath{\ddagger}}
        \par
      }

      \vspace{6pt}


      {\fontsize{10}{12}\selectfont
        \textsuperscript{1} Sichuan University \qquad
        \textsuperscript{2} Chongqing University\\
        \textsuperscript{3} University of Electronic Science and Technology of China\\
        \textsuperscript{4} Hokkaido University \qquad
        \textsuperscript{5} OPPO AI Center
        \par
      }

      \vspace{5pt}


      {\fontsize{9}{11.5}\selectfont
        \{wuzhaowang,liaolin,nongyuxiang2003\}@stu.scu.edu.cn,
        duboyong@stu.cqu.edu.cn,
        dww@stu.uestc.edu.cn\\
        \{yinkang,zhangyi13,wuxiaotong,yuanlunxi\}@oppo.com,
        kaixin.deng.d6@elms.hokudai.ac.jp \\
        Correspondence to : Hua Yan $<$yanhua@scu.edu.cn$>$
        \par
      }
    }

  \else

    \begin{icmlauthorlist}
      \icmlauthor{Anonymous Authors}{}
    \end{icmlauthorlist}

  \fi

  \vskip 0.2in

]


\makeatletter

\begingroup
  \icmlcorrespondingauthor{Hua Yan}{yanhua@scu.edu.cn}
  \renewcommand{\footnotetext}[1]{}
  \printAffiliationsAndNotice{}
\endgroup

\makeatother

\ificmlshowauthors
  \customAuthorNotice
\fi

\raggedbottom



\begin{abstract}
Image aesthetic assessment (IAA) is commonly evaluated with the Pearson linear correlation coefficient (PLCC) and the Spearman rank correlation coefficient (SRCC), which measure the agreement between predicted and reference scores. However, the absolute-error and pairwise-preference rewards used by existing reinforcement learning methods do not explicitly optimize either metric. We propose ARM (Aligning Rewards with Metrics), a reinforcement learning method that incorporates PLCC and SRCC directly into the reward. ARM samples multiple responses per image, assembles score lists from images of the same dataset, and uses a combination of PLCC and SRCC as the list-level objective. To obtain response-level feedback, ARM builds a counterfactual list by replacing one predicted score with the mean score of the other responses for the same image while keeping the predictions for all other images fixed. The difference between the objectives of the original and the counterfactual list is a reward that measures the contribution of this response to the list-level correlation. We evaluate ARM on six public benchmarks and on ARM-5K, a new test set built from 20K internal OPPO smartphone photographs. Averaged over the seven benchmarks, ARM achieves the highest PLCC and SRCC among all compared methods, with relative improvements of 3.18\% and 3.62\% over Aes-R1, the strongest reinforcement learning baseline.
\end{abstract}

\begin{figure*}[t]
  \centering
  \includegraphics[width=\textwidth]{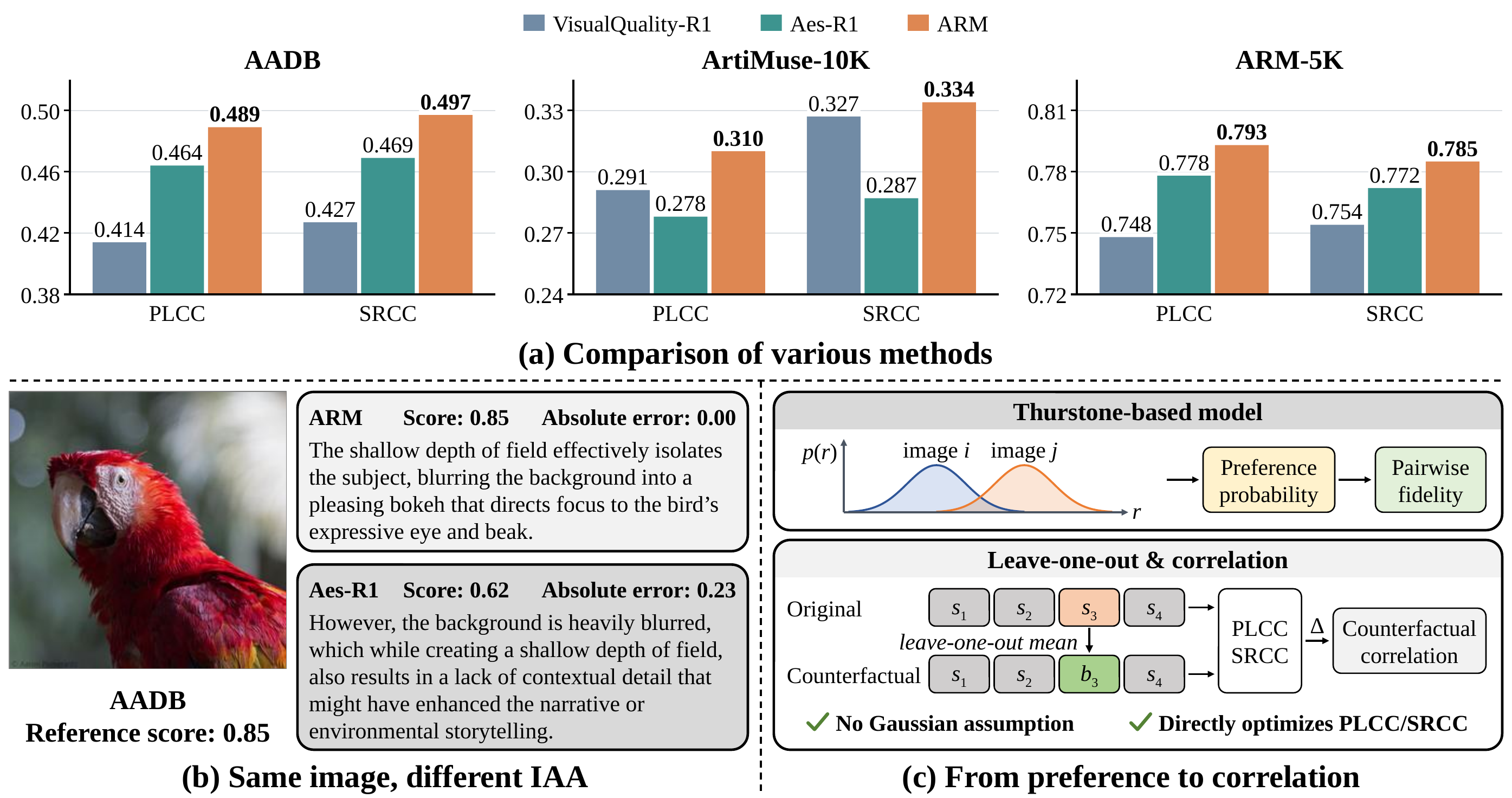}
  \caption{\textbf{Motivation.} (a) PLCC and SRCC of three reinforcement learning methods on three benchmarks that are not used for training. (b) Excerpts from the responses of ARM and Aes-R1 to the same AADB image. (c) Thurstone-based rewards optimize a pairwise preference surrogate, whereas ARM credits each response with the change in list-level PLCC and SRCC that results from replacing its score with the mean score of the other responses for the same image.} 
  \label{fig:motivation} \vspace{-5mm}
\end{figure*}

\section{Introduction}

Image aesthetic assessment (IAA) aims to predict aesthetic scores that agree with human judgments and supports applications such as image selection, photography assistance, and visual content management \citep{deng2017image,sheng2018attention,daryanavard2025deep}. Aesthetic judgments depend on multiple interacting factors, including composition, color, lighting, and subject presentation \citep{zangwill2003aesthetic,jacobsen2002aesthetic}. Multimodal large language models (MLLMs) \citep{zhang2024vision} provide a foundation for assessing these factors through joint visual and textual understanding. Their scoring performance is commonly evaluated with the Pearson linear correlation coefficient (PLCC) \citep{benesty2009pearson} and the Spearman rank correlation coefficient (SRCC) \citep{zar2005spearman}, which measure the linear agreement and the ranking consistency between predicted and reference scores across images. These evaluation criteria motivate training objectives that explicitly account for relationships among scores of different images.

Reinforcement learning (RL) enables MLLMs to learn from rewards computed on their generated responses \citep{kaelbling1996reinforcement,wiering2012reinforcement,sutton1998reinforcement,li2017deep}. In visual assessment, representative approaches guide policy optimization with absolute scoring errors, pairwise preferences, or combination of both. VisualQuality-R1 \citep{wu2026visualquality} constructs ranking rewards from comparative probabilities under the Thurstone model \citep{luce1994thurstone}, while Aes-R1 \citep{liu2026unlocking} combines a related pairwise preference reward with absolute-error supervision. These rewards provide useful learning signals, but they do not explicitly optimize PLCC and SRCC used for evaluation. Absolute-error rewards measure numerical deviations for individual images, whereas pairwise preference rewards assess comparisons between images through a probabilistic surrogate. Improving these objectives can improve correlation, but objectives themselves do not measure changes in either evaluation metric. This motivates a simple approach: incorporating PLCC and SRCC directly into training reward, as contrasted in Figure~\ref{fig:motivation}(c).

Implementing this approach requires addressing two issues. First, both correlation metrics depend jointly on the predictions for multiple images. Assigning the same list-level reward to every response provides shared feedback without distinguishing the contribution of each response, so a response may receive a high reward partly because the predictions for other images are accurate. Second, correlation alone does not determine the absolute score scale. Both PLCC and SRCC remain unchanged under a positive affine transformation of the predictions, even though the deviations from the reference scores change. An effective reward design should therefore provide response-level feedback for list-level correlation while retaining supervision on absolute scores. Although SRCC involves non-differentiable ranking operations, it can be used directly as a reward, because policy-gradient optimization does not differentiate through the reward computation.

To address these issues, we propose ARM (\textbf{A}ligning \textbf{R}ewards with \textbf{M}etrics), an RL method that combines counterfactual correlation feedback with absolute-error supervision. ARM constructs image lists within each dataset and samples multiple responses independently for each image. The predicted scores are assembled into lists, and a weighted combination of PLCC and SRCC defines the list-level objective. For each response, ARM constructs a counterfactual list by replacing its predicted score with the mean score of the other responses for the same image while keeping the predictions for all other images fixed. The difference between the objectives of the original and the counterfactual list measures the contribution of the response to the correlation relative to this alternative prediction. This construction turns list-level metric changes into response-level rewards without a separately learned reward model. An absolute-error reward further anchors the predictions to the reference scores. We evaluate ARM on six public IAA benchmarks and on ARM-5K, a test set that we construct from internal smartphone photographs. Averaged over the seven benchmarks, ARM improves PLCC and SRCC by 3.18\% and 3.62\% relative to SOTA. Figure~\ref{fig:motivation}(a) shows the results on three benchmarks unseen during training, and Figure~\ref{fig:motivation}(b) an example response.

\begin{figure*}[!t]
  \centering
  \includegraphics[width=\linewidth]{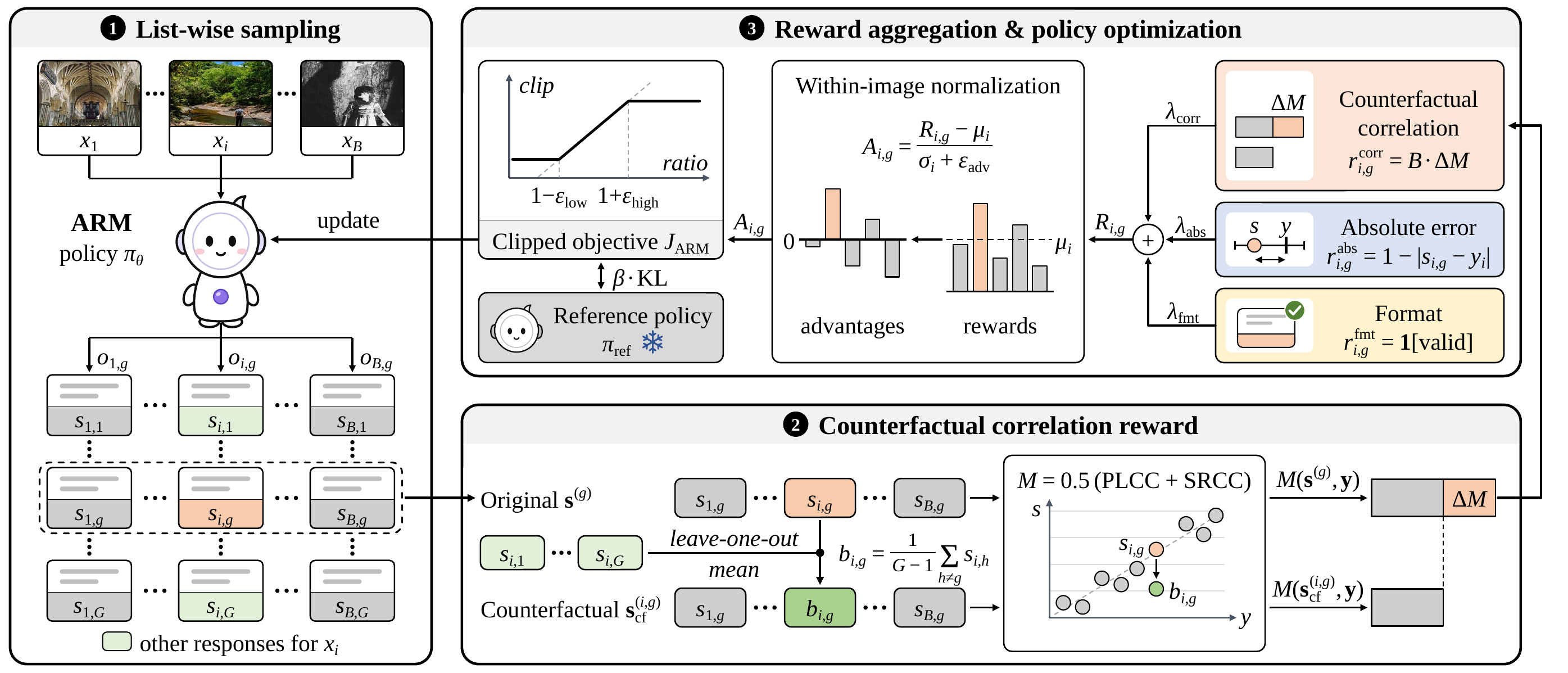}
  \caption{\textbf{Overview of ARM.} \step{1}~$B$ images are sampled from the same dataset and $G$ responses are generated per image. After an independent shuffle for each image, the scores with the same index $g$ form the list $\smash{\svec^{(g)}}$. \step{2}~For each response, a counterfactual list replaces its score $s_{i,g}$ with the leave-one-out mean $b_{i,g}$ of the other $G-1$ scores for the same image and keeps all other predictions fixed. The resulting change $\Delta M$ of the combined PLCC and SRCC objective is the response-level correlation reward. \step{3}~Reward is combined with absolute-error and format rewards, normalized within each image, and used in a clipped policy with KL penalty toward reference policy.} \vspace{-3mm}
  \label{fig:model}
\end{figure*}

The main contributions of this paper are threefold:

\begin{itemize}
\item We introduce ARM, an RL method for image aesthetic assessment that incorporates PLCC and SRCC directly into the reward and thereby aligns reward computation with the evaluation metrics.

\item We develop a counterfactual correlation reward that provides response-level feedback through controlled score substitution, and combine it with absolute-error supervision to constrain numerical deviations.

\item We demonstrate the effectiveness of ARM on six public benchmarks and on ARM-5K, an additional industrial test set, and examine the contribution of each reward component in ablation studies.
\end{itemize}

\section{Related Work}

\subsection{Image Aesthetic Assessment and Reinforcement Learning}

Research on IAA covers aesthetic scoring, relative ranking, rating distribution prediction, and textual explanation. AVA \citep{murray2012ava} provides large-scale multi-rater annotations, while \citet{kong2016photo} incorporate relative ranking constraints to model aesthetic relationships across images. NIMA \citep{talebi2018nima} predicts rating distributions rather than only mean scores. MLSP \citep{hosu2019effective} and MUSIQ \citep{ke2021musiq} improve visual representations through multi-level spatially pooled features and multi-scale Transformers, respectively. More recent methods build on pre-trained visual and multimodal representations. IAA-LQ \citep{xiong2024image} and MMLQ \citep{xiong2024multi} use learnable queries to extract aesthetic information, while Q-Align \citep{wu2023q} learns text-defined rating levels for visual scoring. AesExpert \citep{huang2024aesexpert}, HumanAesExpert \citep{liao2025humanaesexpert}, and ArtiMuse \citep{cao2026artimuse} extend aesthetic assessment toward richer perception and explanation. Complementing these models, AesBench \citep{huang2024aesbench} provides an expert-annotated benchmark for evaluating the aesthetic perception of MLLMs. RL allows generative models to be optimized with task-specific rewards, and PPO \citep{schulman2017proximal}, GRPO \citep{shao2024deepseekmath}, and DAPO \citep{yu2026dapo} are policy optimization methods widely used in post-training. In the related field of image quality assessment, Q-Insight \citep{li2026q} jointly optimizes score regression and degradation perception. VisualQuality-R1 \citep{wu2026visualquality} uses Thurstone-based comparative probabilities to construct fidelity rewards for ranking, while EvoQuality \citep{wen2026self} derives pseudo-rankings through pairwise majority voting on model outputs for self-supervised RL. For IAA, Aes-R1 \citep{liu2026unlocking} combines absolute-error supervision with pairwise ranking rewards, and PreferThinker \citep{xu2025preferthinker} applies RL to personalized image preference assessment through preference profile prediction. These approaches demonstrate the importance of reward design for visual assessment. In contrast to them, ARM incorporates the evaluation metrics PLCC and SRCC directly into a list-level objective and uses counterfactual score substitution to convert changes in this objective into response-level feedback. This simple design aligns the reward computation with correlation-based evaluation. 
\begin{figure*}[!t]
  \centering
  \includegraphics[width=\textwidth]{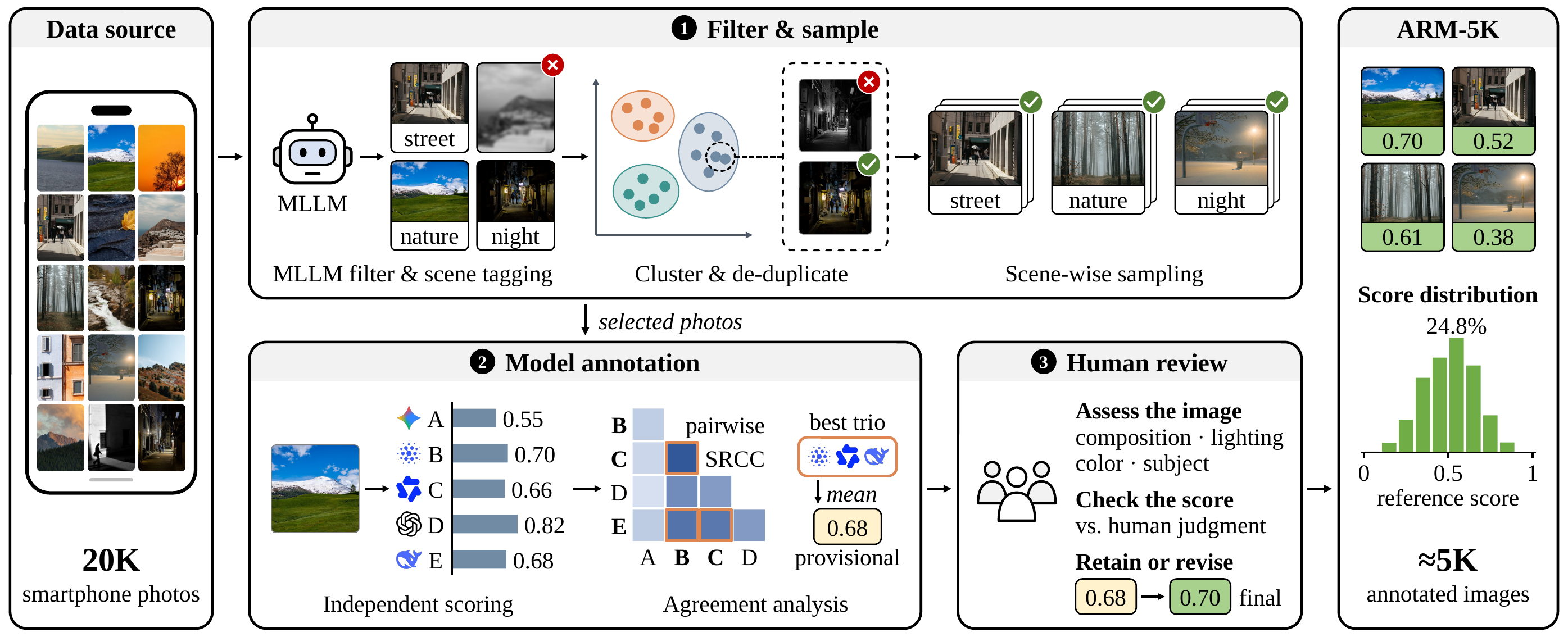}
  \caption{\textbf{Construction of ARM-5K.} From 20K internal smartphone photographs, we \step{1}~filter the photographs and assign scene tags with an MLLM, cluster and de-duplicate them, and sample photographs by scene. \step{2}~score every selected photograph with five MLLMs (A-E) and average the scores of the three-model ensemble with the highest agreement into a provisional score. And \step{3}~have human reviewers check the provisional score and revise it where necessary.} \vspace{-6mm}
  \label{fig:arm-5k}
\end{figure*}
\subsection{List-wise Optimization and Counterfactual Credit Assignment}

Learning-to-rank methods model relationships among samples through pairwise or list-wise objectives. RankNet \citep{burges2005learning} learns pairwise preference probabilities, while ListNet \citep{cao2007learning} and ListMLE \citep{xia2008listwise} formulate list-wise objectives through probability matching and permutation likelihood, respectively. LambdaLoss \citep{wang2018lambdaloss} further develops metric-driven ranking losses, connecting training objectives with ranking evaluation criteria. To address the non-smoothness of rank-based metrics, SoftRank \citep{taylor2008softrank} constructs smooth approximations of ranking objectives. NeuralSort \citep{grover2019stochastic} and SoftSort \citep{prillo2020softsort} introduce continuous relaxations of sorting operations, while \citet{blondel2020fast} develop differentiable sorting and ranking operators with applications to the optimization of Spearman correlation. SCST \citep{rennie2017self} directly optimizes sequence-level evaluation metrics for image captioning without differentiating through the metric computation. Similarly, ARM uses metric-derived rewards for policy optimization, so that PLCC and SRCC are computed directly from discrete predictions without differentiable relaxations. ARM is further inspired by the leave-one-out principle of RLOO \citep{ahmadian2024back}, which uses the mean reward of the other responses to the same prompt as a baseline. ARM replaces the predicted score of each response with the mean predicted score of the other responses for the same image, keeps the remaining predictions fixed, and recomputes the list-level correlation objective. The resulting metric difference provides response-level feedback. Unlike standard RLOO, ARM applies the leave-one-out operation to predicted scores before metric evaluation rather than to response-level rewards, and unlike COMA \citep{foerster2018counterfactual}, it requires no learned critic.

\section{Method} 

\subsection{Problem Formulation and Overview}

IAA aims to predict image scores that agree with human aesthetic judgments. The training data comprise several aesthetic datasets, each of which consists of images $x_i$ with normalized reference scores $y_i\in[0,1]$, i.e., mean opinion scores. Given an image $x_i$ and a text prompt $p$, the MLLM policy $\pi_\theta$ generates a response $o_i\sim\pi_\theta(\cdot\mid x_i,p)$ that contains a reasoning passage and a final score, and a deterministic parser $f$ extracts the predicted score $s_i=f(o_i)\in[0,1]$.

IAA requires both that the predicted score of each image is close to its reference score and that the relations among the scores of different images agree with human judgments. A per-image error provides direct numerical supervision but does not measure cross-image correlation, whereas a list-level correlation characterizes the joint prediction but does not reveal the contribution of an individual response. As shown in Figure~\ref{fig:model}, ARM therefore proceeds in three steps: it samples a list of images from one dataset and several responses per image, converts changes in the list-level correlation into response-level rewards through counterfactual substitution, and combines this reward with absolute-error and format rewards to update the policy with within-image normalized advantages.

\begin{table*}[t]
  \centering
  \caption{Agreement among the scoring MLLMs on ARM-5K for all 26 combinations of two or more models. A--E denote Gemini-3.5-flash-lite, GLM-5.3-flash \citep{zeng2026glm}, Qwen3.8-flash \citep{qiu2026design,team2026qwen3}, GPT-5.4-mini, and DeepSeek-v4.1-flash-1017 \citep{xu2026deepseek}. SRCC, PLCC, and MAE are averaged over the model pairs of a combination on valid paired scores. ICC denotes ICC(A,$k$) on complete cases. \marklegend.} 
  \armtable{6.5}{7.5}{3.5pt}{0pt}
  \label{tab:ova-model-combinations}
  \resizebox{\textwidth}{!}{%
    
\begin{tabular*}{\linewidth}{
    @{\extracolsep{\fill}}
    lrrrr
    @{\hspace{7pt}
      {\color{black!7}\vrule width 2pt}
      {\color{black!20}\vrule width 3pt}
      {\color{black!7}\vrule width 2pt}
      \hspace{7pt}}
    lrrrr@{}
}
\toprule
\textbf{Comb.}
& \textbf{SRCC}$\uparrow$
& \textbf{PLCC}$\uparrow$
& \textbf{MAE}$\downarrow$
& \textbf{ICC(A,$k$)}$\uparrow$
&
\textbf{Comb.}
& \textbf{SRCC}$\uparrow$
& \textbf{PLCC}$\uparrow$
& \textbf{MAE}$\downarrow$
& \textbf{ICC(A,$k$)}$\uparrow$ \\
\cmidrule(lr){1-5}
\cmidrule(lr){6-10}

AB & 0.6586 & 0.6526 & 0.0931 & 0.7781
& ACD & 0.6661 & 0.6738 & 0.1117 & 0.8341 \\

AC & 0.6449 & 0.6407 & 0.0993 & 0.7639
& ACE & 0.6922 & 0.6966 & 0.1028 & 0.8518 \\

AD & 0.6270 & 0.6420 & 0.1268 & 0.7087
& ADE & 0.6724 & 0.6854 & 0.1130 & 0.8390 \\

AE & 0.6627 & 0.6692 & 0.1147 & 0.7391
& BCD & 0.7594 & 0.7726 & 0.0982 & 0.8895 \\

BC & \best{0.8058} & \best{0.8212}
   & \best{0.0740} & 0.8992
& \sel BCE & \sel \second{0.7835}
   & \sel \second{0.7966}
   & \sel \second{0.0885} & \sel 0.9046 \\

BD & 0.7457 & 0.7578 & 0.1116 & 0.8157
& BDE & 0.7496 & 0.7639 & 0.1021 & 0.8850 \\

BE & 0.7756 & 0.7888 & 0.0972 & 0.8414
& CDE & 0.7410 & 0.7546 & 0.1002 & 0.8893 \\

CD & 0.7265 & 0.7389 & 0.1091 & 0.8218
& ABCD & 0.7014 & 0.7089 & 0.1023 & 0.8909 \\

CE & 0.7691 & 0.7798 & 0.0943 & 0.8530
& ABCE & 0.7195 & 0.7254 & 0.0954 & 0.9012 \\

DE & 0.7276 & 0.7450 & 0.0974 & 0.8530
& ABDE & 0.6995 & 0.7093 & 0.1068 & 0.8867 \\

ABC & 0.7031 & 0.7048 & 0.0888 & 0.8750
& ACDE & 0.6930 & 0.7026 & 0.1069 & 0.8877 \\

ABD & 0.6771 & 0.6841 & 0.1105 & 0.8350
& BCDE & 0.7584 & 0.7719 & 0.0973 & \best{0.9166} \\

ABE & 0.6990 & 0.7036 & 0.1017 & 0.8510
& ABCDE & 0.7144 & 0.7236 & 0.1018 & \second{0.9161} \\

\bottomrule
\end{tabular*}

}
\vspace{-3mm}
\end{table*}

\subsection{List-wise Sampling}

Aesthetic datasets follow different annotation protocols and scoring conventions, so scores that are normalized to the same range do not necessarily share the same semantic scale. ARM therefore always computes correlation within a single dataset: each list consists of $B$ distinct images $\{(x_i,y_i)\}_{i=1}^{B}$ sampled from the same dataset. For every image, the behavior policy $\pold$ generates $G$ responses, from which the scores are parsed:
\begin{equation}
\begin{gathered}
o_{i,g}\sim\pold(\cdot\mid x_i,p),\\
 s_{i,g}=f(o_{i,g}),\qquad i=1,\ldots,B,\quad g=1,\ldots,G.
\end{gathered}
\label{eq:rollout}
\end{equation}
To aggregate predictions across images, we independently shuffle the $G$ responses of each image and collect the responses that share the same index. With $s_{i,g}$ henceforth denoting the shuffled scores, the $g$-th score list and the list of reference scores are
\begin{equation}
\begin{gathered}
\svec^{(g)}=(s_{1,g},\ldots,s_{B,g})^{\top},\\
 \yvec=(y_1,\ldots,y_B)^{\top}.
\end{gathered}
\label{eq:lists}
\end{equation}
One sampling step thus yields $G$ score lists. Each list contains exactly one prediction per image, and each response belongs to exactly one list. The shuffling prevents the generation order from acting as a fixed pairing rule across images.

\subsection{Counterfactual Correlation Reward}

\textbf{List-level objective.} ARM evaluates a score list $\svec$ against $\yvec$ with the two metrics used at test time. PLCC, denoted by $\plcc(\svec,\yvec)$, is the Pearson correlation between predicted and reference scores and measures their linear agreement. SRCC measures the consistency of the two rankings and equals the PLCC of the rank vectors, $\srcc(\svec,\yvec)=\plcc(\rank(\svec),\rank(\yvec))$, where tied scores receive their average rank. The list-level objective combines the two metrics:
\begin{equation}
M(\svec,\yvec)=\alpha\,\plcc(\svec,\yvec)+(1-\alpha)\,\srcc(\svec,\yvec),
\label{eq:list_objective}
\end{equation}
where $\alpha\in[0,1]$ balances linear agreement and rank consistency. We use $\alpha=0.5$.

\textbf{Response-level counterfactual substitution.} The objective $M$ is determined jointly by the predictions for all $B$ images. Assigning $M(\svec^{(g)},\yvec)$ to every response in the list would not separate the contribution of one response from that of the others. For the response $o_{i,g}$, we therefore construct a counterfactual list that differs from $\svec^{(g)}$ only in its $i$-th entry, which is replaced by the leave-one-out mean of the other $G-1$ scores for the same image:
\begin{equation}
\begin{gathered}
b_{i,g}=\frac{1}{G-1}\sum_{h\neq g}s_{i,h},\\
\scf=\big(s_{1,g},\ldots,s_{i-1,g},\,b_{i,g},\,s_{i+1,g},\ldots,s_{B,g}\big)^{\top}.
\end{gathered}
\label{eq:counterfactual_list}
\end{equation}
The replacement $b_{i,g}$ does not include the score of the response itself, and the predictions for all other images remain unchanged. The counterfactual correlation reward is the resulting change of the list-level objective,
\begin{equation}
\rcorr=B\,\big[M(\svec^{(g)},\yvec)-M(\scf,\yvec)\big],
\label{eq:correlation_reward}
\end{equation}
The factor \(B\) is intended to align the relevance-based rewards with the expected-value gradients of the list-level objective function. We provide a detailed analysis and derivation in Appendix~\ref{app:arm_pg}.

\begin{table*}[t]
  \centering
  \caption{Score distributions on ARM-5K. Each entry is the percentage (\%) of valid scores that fall into the score bin, for the five scoring MLLMs (IDs as in Table~\ref{tab:ova-model-combinations}) and for the final reference scores.}
  \label{tab:model_score_distribution}
  \armtable{6.5}{7.5}{3.5pt}{0pt}
  \resizebox{\textwidth}{!}{%
\begin{tabular}{ll*{10}{c}}
\toprule
& & \multicolumn{10}{c}{Score bin} \\
\cmidrule(lr){3-12}
ID & Scorer & 0.0--0.1 & 0.1--0.2 & 0.2--0.3 & 0.3--0.4 & 0.4--0.5 & 0.5--0.6 & 0.6--0.7 & 0.7--0.8 & 0.8--0.9 & 0.9--1.0 \\
\midrule
A & Gemini-3.5-flash-lite     & 0.09 & 3.80 & 3.41 & 21.80 & 12.88 & 48.89 & 9.11 & 0.02 & 0.00 & 0.00 \\
B & GLM-5.3-flash             & 0.30 & 2.61 & 9.61 & 21.01 & 23.98 & 17.97 & 16.37 & 6.33 & 1.78 & 0.04 \\
C & Qwen3.8-flash             & 0.09 & 1.45 & 9.00 & 17.95 & 21.90 & 20.85 & 18.57 & 6.48 & 3.69 & 0.02 \\
D & GPT-5.4-mini              & 0.36 & 2.97 & 4.94 & 12.63 & 18.38 & 14.17 & 21.13 & 17.82 & 7.09 & 0.51 \\
E & DeepSeek-v4.1-flash-1017  & 0.28 & 2.52 & 5.55 & 12.67 & 17.09 & 15.55 & 23.60 & 17.98 & 4.61 & 0.15 \\
\midrule
\ours \multicolumn{2}{l}{\textbf{ARM-5K} (final reference scores)} & 0.19 & 2.10 & 7.09 & 16.18 & 20.55 & 24.83 & 18.83 & 8.06 & 2.16 & 0.00 \\
\bottomrule
\end{tabular}

}
\vspace{-2mm}
\end{table*}

\subsection{Reward Aggregation and Policy Optimization}

\textbf{Absolute-error and format rewards.} Correlation alone does not determine the absolute values of the predictions: any positive affine transformation of all scores leaves PLCC and SRCC unchanged while altering the errors with respect to the reference scores. We therefore add an absolute-error reward and a format reward,
\begin{equation}
\begin{gathered}
\rabs=1-\lvert s_{i,g}-y_i\rvert,\\
 \rfmt=\mathbf{1}\big[\,o_{i,g}\text{ is valid}\,\big],
\end{gathered}
\label{eq:absolute_reward}
\end{equation}
where a response is valid if it follows the required structure and contains a parseable, finite score within $[0,1]$. The total reward is the weighted sum
\begin{equation}
R_{i,g}=\lcorr\,\rcorr+\labs\,\rabs+\lfmt\,\rfmt.
\label{eq:combined_reward}
\end{equation}

\textbf{Policy optimization.} Let $\mu_i$ and $\sigma_i$ be the mean and the standard deviation of the total rewards $\{R_{i,g}\}_{g=1}^{G}$ of image $x_i$, and let $o_{i,g,t}$ denote the $t$-th of the $T_{i,g}$ tokens of $o_{i,g}$ and $o_{i,g,<t}$ the tokens preceding it. The within-image normalized advantage and the token-level probability ratio between the current policy and the behavior policy are
\begin{equation}
\begin{gathered}
A_{i,g}=\frac{R_{i,g}-\mu_i}{\sigma_i+\eadv},\\
w_{i,g,t}=\frac{\pi_\theta(o_{i,g,t}\mid x_i,p,o_{i,g,<t})}{\pold(o_{i,g,t}\mid x_i,p,o_{i,g,<t})},
\end{gathered}
\label{eq:advantage}
\end{equation}
where $\eadv$ is a small constant. With $\bar{w}_{i,g,t}=\clip(w_{i,g,t},\,1-\elow,\,1+\ehigh)$ denoting the ratio clipped to an asymmetric interval, ARM maximizes the clipped objective
\begin{flalign}
&\begin{aligned}
&\Jarm(\theta)=\frac{1}{T}\sum_{i=1}^{B}
\sum_{g=1}^{G}\sum_{t=1}^{T_{i,g}}\\
&\times\Big[\min\big(w_{i,g,t}A_{i,g},\bar{w}_{i,g,t}A_{i,g}\big)
-\beta\,\KL\big(\pi_\theta\,\|\,\pref\big)\Big],
\end{aligned}
&&
\label{eq:ARM_objective}
\end{flalign}
where $T=\sum_{i,g}T_{i,g}$ is the total number of generated tokens. The KL term regularizes the current policy toward the fixed reference policy $\pref$ with strength $\beta$, it compares the two next-token distributions in the context of $o_{i,g,t}$ and is estimated from the sampled tokens as in GRPO \citep{shao2024deepseekmath}.

\section{Experiments}

\subsection{Experimental Setup}

\textbf{Datasets and baselines.} The training set contains 24K randomly selected images: 12K from AVA \citep{murray2012ava}, 6K from PARA \citep{yang2022personalized}, and 6K from TAD66K \citep{he2022rethinking}. We evaluate on seven IAA benchmarks: AVA, PARA, TAD66K, AADB \citep{kong2016photo}, ArtiMuse-10K \citep{cao2026artimuse}, FLICKR-AES \citep{ren2017personalized}, and ARM-5K. The last four are not used for training. For the six public benchmarks, we follow the standard test splits, which contain 19,930, 3,000, 14,079, 1,000, 1,002, and 4,049 images, respectively. We compare ARM with three categories of baselines. \textbf{(1) Hand-crafted methods:} NIQE \citep{mittal2012making} and BRISQUE \citep{mittal2012no}. \textbf{(2) Vanilla MLLMs:} LLaVA-OneVision-7B (LLaVA-OV-7B) \citep{li2024llava}, LLaVA-NeXT-8B \citep{li2024llavanext-strong}, Qwen3-VL-8B and Qwen3-VL-32B \citep{bai2025qwen3}, and InternVL3-8B and InternVL3-38B \citep{zhu2025internvl3}. \textbf{(3) RL-based MLLMs:} Q-Insight \citep{li2026q}, VisualQuality-R1 \citep{wu2026visualquality}, and Aes-R1 \citep{liu2026unlocking}. ARM and all RL-based baselines are initialized from Qwen3-VL-8B-Instruct \citep{bai2025qwen3}.

\begin{table*}[h]
  \centering
  \caption{Comparison on seven IAA benchmarks. RL-based MLLMs and ARM are trained on AVA, PARA, and TAD66K (in-domain). Other benchmarks are unseen. \marklegend.}
  \label{tab:main_results}
  \armtable{9}{11}{5.5pt}{0pt}
  \resizebox{\textwidth}{!}{%
\begin{tabular}{l*{8}{Gc}}
\toprule
& \multicolumn{6}{G}{In-domain benchmarks} & \multicolumn{8}{G}{Unseen benchmarks} & \multicolumn{2}{G}{} \\
\cmidrule(l{\dimexpr\armgap+\tabcolsep\relax}r{\tabcolsep}){2-7}
\cmidrule(l{\dimexpr\armgap+\tabcolsep\relax}r{\tabcolsep}){8-15}
& \multicolumn{2}{G}{AVA} & \multicolumn{2}{G}{PARA} & \multicolumn{2}{G}{TAD66K} & \multicolumn{2}{G}{AADB} & \multicolumn{2}{G}{ArtiMuse-10K} & \multicolumn{2}{G}{FLICKR-AES} & \multicolumn{2}{G}{ARM-5K} & \multicolumn{2}{G}{Average} \\
\cmidrule(l{\dimexpr\armgap+\tabcolsep\relax}r{\tabcolsep}){2-3}
\cmidrule(l{\dimexpr\armgap+\tabcolsep\relax}r{\tabcolsep}){4-5}
\cmidrule(l{\dimexpr\armgap+\tabcolsep\relax}r{\tabcolsep}){6-7}
\cmidrule(l{\dimexpr\armgap+\tabcolsep\relax}r{\tabcolsep}){8-9}
\cmidrule(l{\dimexpr\armgap+\tabcolsep\relax}r{\tabcolsep}){10-11}
\cmidrule(l{\dimexpr\armgap+\tabcolsep\relax}r{\tabcolsep}){12-13}
\cmidrule(l{\dimexpr\armgap+\tabcolsep\relax}r{\tabcolsep}){14-15}
\cmidrule(l{\dimexpr\armgap+\tabcolsep\relax}r{\tabcolsep}){16-17}
Method & PLCC & SRCC & PLCC & SRCC & PLCC & SRCC & PLCC & SRCC & PLCC & SRCC & PLCC & SRCC & PLCC & SRCC & PLCC & SRCC \\
\midrule
\multicolumn{17}{l}{\grouplabel{Hand-crafted methods}} \\
NIQE                         & \mns 0.002 & \textminus 0.028 & 0.355 & 0.248 & 0.043 & 0.016 & \mns 0.056 & \textminus 0.061 & \mns 0.027 & 0.020 & 0.087 & 0.044 & 0.198 & 0.185 & 0.085 & 0.061 \\
BRISQUE                      & 0.011 & 0.015 & 0.129 & 0.078 & 0.045 & 0.035 & \mns 0.013 & 0.002 & \mns 0.023 & 0.005 & \mns 0.091 & \textminus 0.093 & 0.013 & \textminus 0.019 & 0.010 & 0.003 \\
\midrule
\multicolumn{17}{l}{\grouplabel{Vanilla MLLMs}} \\
LLaVA-OV-7B                  & 0.332 & 0.336 & 0.658 & 0.666 & 0.194 & 0.187 & 0.378 & 0.437 & 0.093 & 0.146 & 0.487 & 0.537 & 0.554 & 0.567 & 0.385 & 0.411 \\
LLaVA-NeXT-8B                & 0.254 & 0.258 & 0.465 & 0.516 & 0.161 & 0.157 & 0.313 & 0.346 & 0.109 & 0.194 & 0.400 & 0.452 & 0.499 & 0.512 & 0.314 & 0.348 \\
Qwen3-VL-8B                  & 0.415 & 0.425 & 0.735 & 0.711 & 0.250 & 0.250 & 0.435 & 0.453 & 0.254 & 0.285 & 0.526 & 0.570 & 0.742 & 0.749 & 0.480 & 0.492 \\
Qwen3-VL-32B                 & 0.454 & 0.464 & 0.770 & 0.733 & 0.285 & 0.278 & \second{0.469} & 0.472 & 0.286 & 0.310 & \second{0.615} & \best{0.638} & 0.773 & 0.769 & 0.522 & \second{0.523} \\
InternVL3-8B                 & 0.078 & 0.334 & 0.338 & 0.673 & 0.067 & 0.190 & 0.100 & 0.470 & 0.013 & 0.234 & \mns 0.012 & 0.467 & 0.164 & 0.641 & 0.107 & 0.430 \\
InternVL3-38B                & 0.388 & 0.395 & 0.715 & 0.685 & 0.248 & 0.240 & 0.440 & \second{0.490} & 0.256 & 0.308 & 0.558 & 0.603 & 0.741 & 0.757 & 0.478 & 0.497 \\
\midrule
\multicolumn{17}{l}{\grouplabel{RL-based MLLMs}} \\
Q-Insight                    & 0.435 & 0.430 & 0.743 & 0.689 & 0.271 & 0.256 & 0.406 & 0.425 & 0.227 & 0.232 & 0.560 & 0.532 & 0.716 & 0.717 & 0.480 & 0.469 \\
VisualQuality-R1             & 0.437 & 0.449 & 0.745 & 0.724 & 0.273 & 0.266 & 0.414 & 0.427 & \second{0.291} & \second{0.327} & 0.560 & 0.601 & 0.748 & 0.754 & 0.495 & 0.507 \\
Aes-R1                       & \second{0.482} & \second{0.470} & \second{0.791} & \second{0.735} & \second{0.311} & \second{0.290} & 0.464 & 0.469 & 0.278 & 0.287 & 0.611 & 0.595 & \second{0.778} & \second{0.772} & \second{0.531} & 0.517 \\
\midrule
\ours \textbf{ARM (Ours)}    & \best{0.491} & \best{0.480} & \best{0.797} & \best{0.740} & \best{0.315} & \best{0.292} & \best{0.489} & \best{0.497} & \best{0.310} & \best{0.334} & \best{0.638} & \second{0.621} & \best{0.793} & \best{0.785} & \best{0.548} & \best{0.536} \\
\bottomrule
\end{tabular}

}

\end{table*}

\textbf{Construction of ARM-5K.} Figure~\ref{fig:arm-5k} illustrates how we constructed ARM-5K from 20,000 internal smartphone photographs. We first used an MLLM to screen the photographs and to assign scene tags. We then clustered the images, removed duplicates, and sampled photographs by scene. Five MLLMs independently scored every selected photograph. To choose a scoring ensemble, we evaluated the inter-model agreement of all 26 combinations of two or more models (Table~\ref{tab:ova-model-combinations}). We selected the three-model ensemble BCE, which comprises GLM-5.3-flash \citep{zeng2026glm}, Qwen3.8-flash \citep{qiu2026design,team2026qwen3}, and DeepSeek-v4.1-flash-1017 \citep{xu2026deepseek}. Its mean pairwise SRCC, PLCC, and MAE are 0.7835, 0.7966, and 0.0885, and its ICC(A,$k$) is 0.9046, the best values among the ten three-model ensembles on all four measures. For each photograph, the arithmetic mean of the three model scores served as the provisional score. Human reviewers then assessed whether this score reflected the overall aesthetic quality of the image and revised it where warranted, which yielded the final reference score. Table~\ref{tab:model_score_distribution} reports the resulting score distribution.

\begin{figure}[t]
  \centering
  \begin{tcolorbox}[enhanced, width=\linewidth, colback=white, colframe=black, boxrule=0.65pt, arc=4pt,
      colbacktitle=armband, coltitle=black, fonttitle=\bfseries\small, title={Text prompt}, titlerule=0pt,
      toptitle=1.5pt, bottomtitle=1.5pt, left=6pt, right=6pt, top=4pt, bottom=4pt]
    \small
    You are an aesthetic expert. Here is the question:

    What is your overall rating on the aesthetic of this picture \texttt{\{\{ image \}\}}? The rating should be a float between 0 and 1, rounded to two decimal places, with 0 representing very poor quality and 1 representing excellent quality. First output the thinking process in \texttt{<reasoning>} \texttt{</reasoning>} tags and then output the final answer with only one score in \texttt{<answer>} \texttt{</answer>} tags.
  \end{tcolorbox}\vspace{-2mm}
  \caption{Text prompt shared by all MLLM-based methods.}
  \label{fig:text-prompt} \vspace{-3mm}
\end{figure}

\textbf{Implementation details.} We conduct all experiments with the ms-swift framework \citep{zhao2025swift} and use vLLM \citep{kwon2023efficient} for inference. For Aes-R1, we follow its two-stage training procedure and keep the original 1:5 ratio of supervised fine-tuning (SFT) to RL samples \citep{liu2026unlocking}. Using random sampling without replacement, stratified by source dataset, we partition the 24K pool into two disjoint subsets of 4K images for SFT and 20K images for RL. For the SFT stage, Qwen3.8-27B \citep{team2026qwen3max}, deployed on 8 parallel processing units (PPUs), generates aesthetic reasoning traces for the 4K images. Then the SFT checkpoint is then trained with RL on the 20K images. For Q-Insight and VisualQuality-R1, we perform RL directly on all 24K images. All MLLM-based methods receive the same prompt, shown in Figure~\ref{fig:text-prompt}. We fine-tune with LoRA \citep{hu2021lora} using rank 32, scaling factor 64, and dropout 0.05 \citep{srivastava2014dropout}, while freezing the vision encoder and the multimodal aligner. Training runs for two epochs with a learning rate of $1\times10^{-6}$, a cosine learning-rate schedule, and a warmup ratio of 0.05 \citep{loshchilov2016sgdr}. Each list contains $B=16$ distinct images from the same dataset, and $G=8$ responses are sampled per image with temperature 1.2 and top-$p$ 1.0 for all methods. We set $\lcorr=\labs=\lfmt=1$ and use a DAPO-style loss \citep{yu2026dapo} with a KL coefficient of $\beta=0.01$ and clipping thresholds of $\elow=0.20$ and $\ehigh=0.28$. The maximum completion length is 512 tokens. All random seeds are set to 42, and all experiments run on 8 NVIDIA H20 GPUs. 

\subsection{Comparison with Existing Methods}

Table~\ref{tab:main_results} compares ARM with hand-crafted methods, vanilla MLLMs, and RL-based MLLMs on seven benchmarks. ARM achieves the highest average PLCC and SRCC, 0.548 and 0.536, and ranks first on 13/14 benchmark--metric pairs. And the only exception is the SRCC on FLICKR-AES, where the larger Qwen3-VL-32B is better. Compared with Aes-R1, ARM improves the average PLCC and SRCC by 3.18\% and 3.62\% in relative terms (computed from the averages before rounding). On the in-domain benchmarks AVA, PARA, and TAD66K, the relative improvements in PLCC/SRCC are 1.87\%/2.13\%, 0.76\%/0.68\%, and 1.29\%/0.69\%, respectively. Notably, the gains extend to benchmarks unseen during training, which demonstrates the generalization capability of ARM: PLCC/SRCC improve by 5.39\%/5.97\% on AADB, 11.51\%/16.38\% on ArtiMuse-10K, and 4.42\%/4.37\% on FLICKR-AES. On ARM-5K, which reflects real-world industrial scenarios, ARM achieves relative improvements of 1.93\% in PLCC and 1.68\% in SRCC. Overall, ARM performs consistently well on both public and industrial benchmarks.

\subsection{Ablation Studies}

\begin{table*}[t]
  \centering
  \caption{Ablation of the reward design. \emph{Abs}: absolute-error reward. \emph{CF}: counterfactual correlation reward. All variants keep the format reward. \marklegend.}
  \label{tab:reward_ablation}
  \armtable{9}{11}{5.5pt}{0pt}
  \resizebox{\textwidth}{!}{%
\begin{tabular}{l*{7}{Gc}}
\toprule
& \multicolumn{6}{G}{In-domain benchmarks} & \multicolumn{6}{G}{Unseen benchmarks} & \multicolumn{2}{G}{} \\
\cmidrule(l{\dimexpr\armgap+\tabcolsep\relax}r{\tabcolsep}){2-7}
\cmidrule(l{\dimexpr\armgap+\tabcolsep\relax}r{\tabcolsep}){8-13}
& \multicolumn{2}{G}{AVA} & \multicolumn{2}{G}{PARA} & \multicolumn{2}{G}{TAD66K} & \multicolumn{2}{G}{AADB} & \multicolumn{2}{G}{ArtiMuse-10K} & \multicolumn{2}{G}{FLICKR-AES} & \multicolumn{2}{G}{Average} \\
\cmidrule(l{\dimexpr\armgap+\tabcolsep\relax}r{\tabcolsep}){2-3}
\cmidrule(l{\dimexpr\armgap+\tabcolsep\relax}r{\tabcolsep}){4-5}
\cmidrule(l{\dimexpr\armgap+\tabcolsep\relax}r{\tabcolsep}){6-7}
\cmidrule(l{\dimexpr\armgap+\tabcolsep\relax}r{\tabcolsep}){8-9}
\cmidrule(l{\dimexpr\armgap+\tabcolsep\relax}r{\tabcolsep}){10-11}
\cmidrule(l{\dimexpr\armgap+\tabcolsep\relax}r{\tabcolsep}){12-13}
\cmidrule(l{\dimexpr\armgap+\tabcolsep\relax}r{\tabcolsep}){14-15}
Reward configuration & PLCC & SRCC & PLCC & SRCC & PLCC & SRCC & PLCC & SRCC & PLCC & SRCC & PLCC & SRCC & PLCC & SRCC \\
\midrule
\multicolumn{15}{l}{\grouplabel{Single reward}} \\
Abs only                 & \best{0.491} & 0.474 & 0.758 & \second{0.737} & 0.297 & 0.273 & 0.453 & 0.457 & \best{0.313} & \second{0.333} & 0.617 & \second{0.620} & 0.488 & 0.482 \\
CF only                  & 0.463 & 0.473 & 0.777 & \best{0.740} & 0.288 & 0.283 & \second{0.482} & \second{0.488} & 0.301 & \best{0.334} & 0.574 & 0.609 & 0.481 & \second{0.488} \\
\midrule
\multicolumn{15}{l}{\grouplabel{Correlation metric}} \\
CF (PLCC)                & \second{0.490} & \second{0.478} & \second{0.786} & 0.733 & \second{0.310} & \second{0.288} & 0.468 & 0.475 & 0.299 & 0.312 & \second{0.627} & 0.618 & \second{0.497} & 0.484 \\
CF (SRCC)                & 0.482 & 0.467 & 0.775 & 0.732 & 0.308 & 0.286 & 0.479 & 0.481 & \second{0.310} & 0.327 & 0.611 & 0.609 & 0.494 & 0.484 \\
\midrule
\multicolumn{15}{l}{\grouplabel{Credit assignment}} \\
Global List              & 0.440 & 0.433 & 0.747 & 0.715 & 0.276 & 0.261 & 0.435 & 0.441 & 0.291 & 0.319 & 0.568 & 0.585 & 0.460 & 0.459 \\
CF (Random)              & 0.447 & 0.441 & 0.756 & 0.716 & 0.278 & 0.265 & 0.449 & 0.461 & 0.286 & 0.310 & 0.568 & 0.580 & 0.464 & 0.462 \\
\midrule
\ours \textbf{ARM (Ours)} & \best{0.491} & \best{0.480} & \best{0.797} & \best{0.740} & \best{0.315} & \best{0.292} & \best{0.489} & \best{0.497} & \second{0.310} & \best{0.334} & \best{0.638} & \best{0.621} & \best{0.507} & \best{0.494} \\
\bottomrule
\end{tabular}

}

\end{table*}

Table~\ref{tab:reward_ablation} evaluates the reward design of ARM with six variants on six benchmarks. \emph{Abs only} and \emph{CF only} use only the absolute-error reward and only the counterfactual correlation reward, respectively. The remaining variants keep the absolute-error reward and modify the correlation reward. \emph{CF (PLCC)} and \emph{CF (SRCC)} compute it from a single metric, i.e., $\alpha=1$ and $\alpha=0$. \emph{Global List} assigns the list-level correlation as a shared reward to all responses of a list, and \emph{CF (Random)} uses the score of a randomly selected response instead of the leave-one-out mean. Combining the absolute-error and counterfactual correlation rewards improves the average PLCC/SRCC by 3.79\%/2.42\% over \emph{Abs only} and by 5.37\%/1.26\% over \emph{CF only}, which demonstrates their complementary roles. Using both correlation metrics also outperforms \emph{CF (PLCC)} and \emph{CF (SRCC)}, by 2.01\%/2.07\% and 2.53\%/2.14\%, respectively, which supports the combination of linear agreement and rank consistency. Response-level credit assignment matters as well: ARM outperforms \emph{Global List} and \emph{CF (Random)} by 10.26\%/7.63\% and 9.20\%/6.89\% in average PLCC/SRCC. These results confirm the advantage of the leave-one-out counterfactual reward.

\begin{figure*}[!h]
  \centering
  \includegraphics[width=1\textwidth]{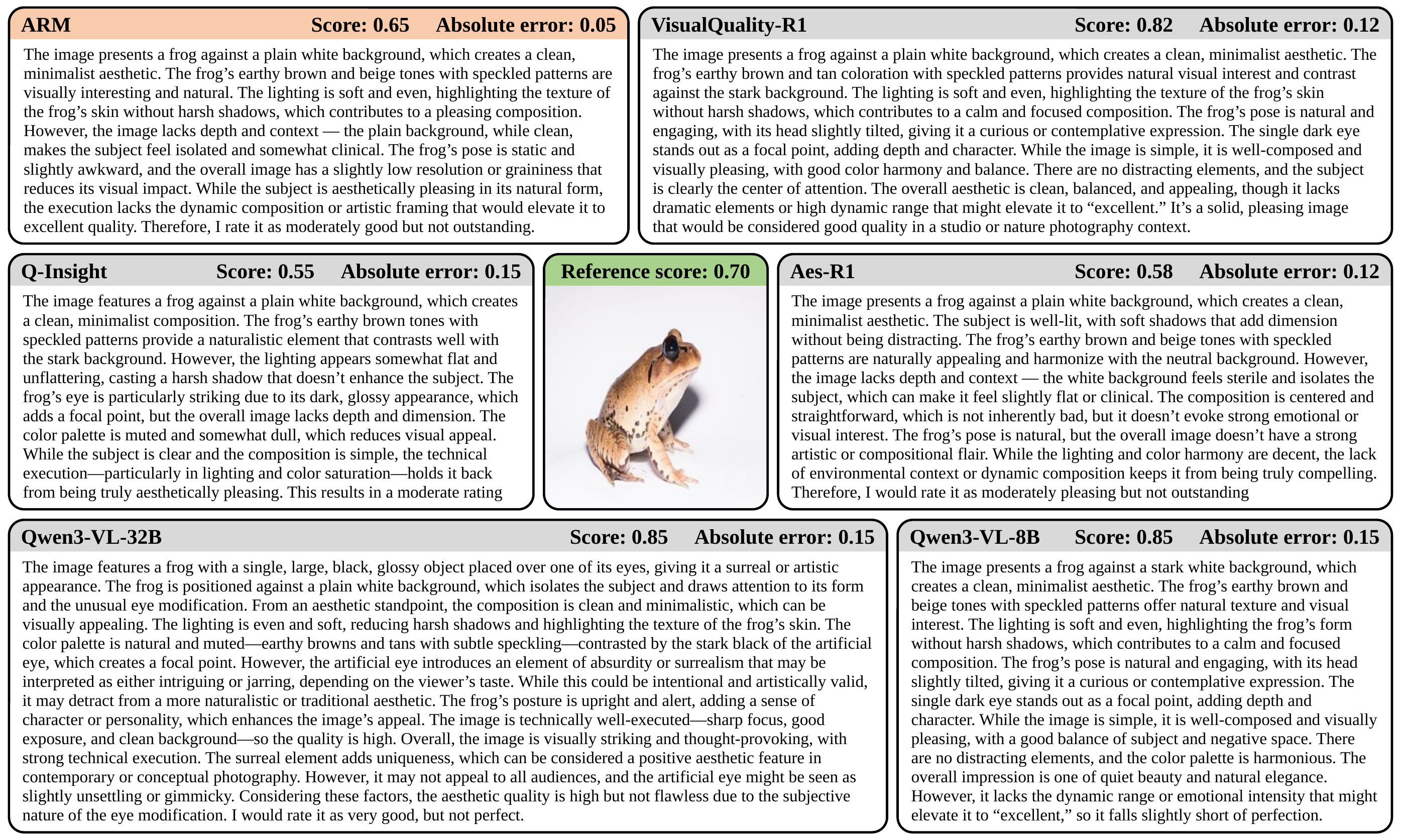}
  \caption{Qualitative comparison of six models on one image. Each response contains a textual analysis and a predicted score. The reference score is shown at the center.}
  \label{fig:example}\vspace{-3mm}
\end{figure*}

\subsection{Case Analysis}

Figure~\ref{fig:example} compares the predicted scores and textual assessments of six models for an image with a reference score of 0.70. ARM predicts 0.65 and thus has the lowest absolute error among the displayed models, 0.05, compared with 0.12 for VisualQuality-R1 and Aes-R1 and 0.15 for Q-Insight, Qwen3-VL-8B, and Qwen3-VL-32B. ARM acknowledges favorable attributes, such as the clean background and soft lighting, while discussing limitations in depth, composition, and visual impact.

\section{Conclusion}

We presented ARM, an RL method for image aesthetic assessment that aligns the training reward with the evaluation metrics PLCC and SRCC. ARM uses counterfactual score substitution to translate changes in list-level correlation into response-level feedback and complements this feedback with absolute-error supervision that anchors the predictions to the reference scores. Experiments on six public benchmarks and on the industrial ARM-5K test set show that ARM achieves the highest average PLCC and SRCC among the compared methods. In future, we will deploy 1B MLLM trained with ARM on smartphones and evaluate its aesthetic predictions in everyday use through feedback from real users.

\bibliographystyle{icml2027}
\bibliography{example_paper}

\newpage
\appendix
\onecolumn

\section{Theory}
\label{app:arm_pg}

\paragraph{Setup.}
Fix a training list \(\mathcal X=((x_i,y_i))_{i=1}^{B}\) and a
prompt \(p\). For each image \(x_i\), sample \(G\geq 2\) responses
independently from the current policy \(\pi_\theta(\cdot\mid x_i,p)\),
with independent sampling across images. Condition on the permutations
used to pair responses into lists. Since the permutations are chosen
independently of the generated responses, conditioning on them
preserves the sampling law. All expectations below are conditional
on the fixed inputs and pairing.

Assume that every sampled response \(o_{i,g}\) has a score
\(s_{i,g}=f(o_{i,g})\) determined by that response alone. The parser
\(f\) and the metric \(M\) in Eq.~(3) are fixed functions, with a
prescribed value for degenerate correlations. We assume locally fixed
policy support and the usual regularity conditions for differentiating
under the sums below.

Let \(M_g=M(\mathbf s^{(g)},\mathbf y)\) be the metric of list \(g\).
For response \(o_{i,g}\), the replacement score and the resulting
metric baseline are
\[
  b_{i,g}=\frac{1}{G-1}\sum_{h\ne g}s_{i,h},
  \qquad
  C_{i,g}=M(\mathbf s_{\mathrm{cf}}^{(i,g)},\mathbf y).
\]
The counterfactual list replaces \(s_{i,g}\) by \(b_{i,g}\) and
keeps the other \(B-1\) image scores fixed. Thus
\(\Delta_{i,g}=M_g-C_{i,g}\) measures how much the sampled score
improves or worsens list agreement relative to its same-image
replacement. The objective is the expected mean metric of the
\(G\) lists:
\begin{equation}
  J_{\mathrm{list}}(\theta\mid\mathcal X)
  :=
  \mathbb E_\theta\!\left[\frac{1}{G}\sum_{g=1}^{G}M_g\right]
  =
  \frac{1}{G}\sum_{g=1}^{G}\mathbb E_\theta[M_g],
  \label{eq:arm_pg_objective}
\end{equation}
where the equality follows from linearity of expectation.

\paragraph{Proposition.}
Let \(\psi_{i,g}=\nabla_\theta\log\pi_\theta(o_{i,g}\mid x_i,p)\)
denote the score function of the complete response. The raw
correlation reward \(r^{\mathrm{corr}}_{i,g}=B\Delta_{i,g}\)
in Eq.~(5) yields an unbiased estimator of the list-objective
gradient when averaged over the \(BG\) responses:
\begin{equation}
  \mathbb E_\theta\!\left[
    \frac{1}{BG}\sum_{g=1}^{G}\sum_{i=1}^{B}
      \psi_{i,g}\,r^{\mathrm{corr}}_{i,g}
  \right]
  =
  \nabla_\theta J_{\mathrm{list}}(\theta\mid\mathcal X).
  \label{eq:arm_pg_unbiased}
\end{equation}

\paragraph{Proof.}
\emph{Step 1. Derive the gradient of the expected list metric.}
Fix a list index \(g\). For a possible tuple of responses
\(O=(o_1,\ldots,o_B)\), let
\(m(O)=M((f(o_1),\ldots,f(o_B)),\mathbf y)\).
By independence across images, the probability of this tuple is
\(P_\theta(O)=\prod_{i=1}^{B}\pi_\theta(o_i\mid x_i,p)\).
Taking the logarithm turns the product into a sum, giving
\[
  \nabla_\theta\log P_\theta(O)
  =
  \sum_{i=1}^{B}\nabla_\theta\log\pi_\theta(o_i\mid x_i,p).
\]
Once \(O\) is given, its metric \(m(O)\) is fixed. Expanding the
expectation over response tuples therefore gives
\begin{align}
  \nabla_\theta\mathbb E_\theta[M_g]
  &=\nabla_\theta\sum_O P_\theta(O)m(O) \notag\\
  &=\sum_O m(O)\,\nabla_\theta P_\theta(O) \notag\\
  &=\sum_O P_\theta(O)m(O)\,\nabla_\theta\log P_\theta(O) \notag\\
  &=\sum_{i=1}^{B}\mathbb E_\theta[\psi_{i,g}M_g].
  \label{eq:arm_pg_one_list}
\end{align}
The second line differentiates the sampling probability. The third
uses \(\nabla_\theta P_\theta=P_\theta\nabla_\theta\log P_\theta\)
on the policy support. The last line substitutes the sum of the
response score functions and applies linearity of expectation.
Thus the derivation also applies to SRCC with discrete ranks:
only the probability of each response tuple is differentiated.

\emph{Step 2. Show that the baseline contributes zero in expectation.}
Let \(\mathcal F_{-(i,g)}\) denote the information given by all
sampled responses except \(o_{i,g}\), together with the fixed inputs
and pairing. Given this information, the other \(G-1\) responses for
image \(i\) determine the replacement \(b_{i,g}\), and the other
\(B-1\) image scores determine the remaining entries of the
counterfactual list. Hence \(C_{i,g}\) is fixed given
\(\mathcal F_{-(i,g)}\).

By independent sampling, the conditional law of \(o_{i,g}\) given
\(\mathcal F_{-(i,g)}\) remains \(\pi_\theta(\cdot\mid x_i,p)\).
Its conditional mean score function is therefore
\begin{align}
  \mathbb E_\theta[\psi_{i,g}\mid\mathcal F_{-(i,g)}]
  &=\sum_o\pi_\theta(o\mid x_i,p)\,
      \nabla_\theta\log\pi_\theta(o\mid x_i,p) \notag\\
  &=\sum_o\nabla_\theta\pi_\theta(o\mid x_i,p) \notag\\
  &=\nabla_\theta\sum_o\pi_\theta(o\mid x_i,p)
    =\nabla_\theta 1=0.
  \label{eq:arm_pg_zero_score}
\end{align}
The last equality uses the fact that the probabilities of all
possible responses sum to one. Taking the conditional expectation
first and pulling the fixed baseline out of the inner expectation
now gives
\begin{align}
  \mathbb E_\theta[\psi_{i,g}C_{i,g}]
  &=\mathbb E_\theta\!\left[
      \mathbb E_\theta[
        \psi_{i,g}C_{i,g}\mid\mathcal F_{-(i,g)}]
    \right] \notag\\
  &=\mathbb E_\theta\!\left[
      C_{i,g}\,
      \mathbb E_\theta[\psi_{i,g}\mid\mathcal F_{-(i,g)}]
    \right]=0.
  \label{eq:arm_pg_zero_baseline}
\end{align}
Consequently, the counterfactual difference preserves the expected
gradient contribution of each response:
\[
  \mathbb E_\theta[\psi_{i,g}\Delta_{i,g}]
  =
  \mathbb E_\theta[\psi_{i,g}M_g]
  -\mathbb E_\theta[\psi_{i,g}C_{i,g}]
  =
  \mathbb E_\theta[\psi_{i,g}M_g].
\]

\emph{Step 3. Account for the factor \(B\).}
Differentiate the finite list average in
Eq.~\eqref{eq:arm_pg_objective}, apply
Eq.~\eqref{eq:arm_pg_one_list} to each list, and use the
baseline cancellation from Step~2:
\begin{align}
  \nabla_\theta J_{\mathrm{list}}(\theta\mid\mathcal X)
  &=\frac{1}{G}\sum_{g=1}^{G}
      \nabla_\theta\mathbb E_\theta[M_g] \notag\\
  &=\frac{1}{G}\sum_{g=1}^{G}\sum_{i=1}^{B}
      \mathbb E_\theta[\psi_{i,g}M_g] \notag\\
  &=\frac{1}{G}\sum_{g=1}^{G}\sum_{i=1}^{B}
      \mathbb E_\theta[\psi_{i,g}\Delta_{i,g}].
  \label{eq:arm_pg_list_difference}
\end{align}
Each list contributes a sum over \(B\) responses, and the objective
averages these sums over \(G\) lists. Dividing both sides by \(B\)
shows that averaging the unscaled differences over all \(BG\)
responses gives
\[
  \mathbb E_\theta\!\left[
    \frac{1}{BG}\sum_{g=1}^{G}\sum_{i=1}^{B}
      \psi_{i,g}\Delta_{i,g}
  \right]
  =\frac{1}{B}\nabla_\theta J_{\mathrm{list}}(\theta\mid\mathcal X).
\]
Multiplying each difference by \(B\), as in
\(r^{\mathrm{corr}}_{i,g}=B\Delta_{i,g}\), cancels the factor
\(1/B\) and yields Eq.~\eqref{eq:arm_pg_unbiased}. Proof end.

\end{document}